\documentclass[10pt,twocolumn,letterpaper]{article}

\usepackage[pagenumbers]{cvpr}

\usepackage{xcolor}

\usepackage{xspace}
\usepackage{amsmath,amssymb}
\usepackage{booktabs}
\usepackage{graphicx}
\usepackage{multirow}

\newcommand{\methodname}{Factor~Forcing\xspace}

\DeclareMathOperator*{\argmin}{arg\,min}

\definecolor{cvprblue}{rgb}{0.21,0.49,0.74}
\usepackage[pagebackref,breaklinks,colorlinks,allcolors=cvprblue]{hyperref}

\def\confName{CVPR}
\def\confYear{2027}

\title{\methodname: Distillation Beyond Teacher Matching for Streaming Talking Avatars}

\author{Zhizhuo Yin \qquad Yuyang Wang \qquad Pan Hui\\
The Hong Kong University of Science and Technology (Guangzhou)
}

\begin{document}
\maketitle
\begin{abstract}
Current video distillation methods match the generation behavior of a large diffusion teacher with a few-step student. For streaming talking avatars, however, teacher matching alone does not explicitly enforce the task properties required at deployment: the student may produce speech-inconsistent lip motion or lose the identity specified by the reference image during autoregressive rollout.
To address the issue, we introduce \methodname, a distillation framework that augments teacher matching with explicit target-factor supervision for lip synchronization and identity preservation.
However, directly applying pretrained pixel-space models such as SyncNet and ArcFace would require decoding predicted videos through a heavyweight VAE during optimization, which is computationally expensive and memory-intensive.
We therefore introduce \textbf{Latent Factor Proxies (LFPs)}, lightweight vision transformers trained to approximate these task-specific representations directly from video latents. The frozen proxies provide differentiable factor supervision while avoiding pixel-space decoding in the generator training loop, thus provide high fidelity while being efficient.
Experiments show that, at the 1.3B scale, Factor Forcing improves the reported task-fidelity metrics over the same-scale state-of-the-art baselines and the 14B generative teacher, while improving frame-level perceptual quality over the same-scale baseline.
Compared with larger 14B avatar models, it achieves competitive task fidelity with less than 1/10 of their per-frame inference latency.
Ablations further indicate that ODE warmup is an important stage for acquiring audio-conditioned lip dynamics, whereas DMD-side lip supervision mainly preserves them during self-forced adaptation.
\end{abstract}

\section{Introduction}
\label{sec:intro}

Streaming talking avatars must satisfy two requirements simultaneously: their frames must follow incoming speech, and they must remain recognizable as the reference person.
Large audio-conditioned video diffusion models provide the needed generative capacity, but their iterative sampling prevents the low latency required for interactive deployment~\cite{gao2025wan}.
Distillation therefore addresses this latency bottleneck by transferring the teacher's generation behavior to a few-step student.
However, using that student autoregressively makes each prediction depend on its own history rather than the teacher's, which creates a train--test mismatch.
Self Forcing addresses this second problem by training on self-generated histories~\cite{huang2025selfforcing}.
Building on these two ideas, AvatarForcing applies local-future sliding-window denoising and a two-stage pipeline of ODE regression followed by distribution matching to talking avatars~\cite{cui2026avatarforcing}.

However, the teacher-matching objective transfers appearance and motion without explicitly optimizing the two task requirements above.
As a result, a student can reproduce a plausible teacher-like face while its mouth motion deviates from the speech or its identity drifts from the reference, especially after self-forced rollout.
This happens because lip synchronization depends on a time-varying audio condition, whereas identity preservation depends on a fixed reference image; generic teacher matching does not directly constrain either factor.
We therefore need task-specific supervision that directs the student toward these attributes instead of coupling them entirely to teacher reproduction.

To provide this supervision without discarding teacher knowledge, we introduce \methodname, a video distillation framework that combines teacher matching with explicit target-factor objectives.
We keep the objectives distinct because lip synchronization follows a changing audio condition, whereas identity preservation follows a fixed reference image; both objectives jointly update the same generator.
Accordingly, we use temporally aligned audio-visual representations for lip synchronization and facial representations with temporal evolution for identity.
The framework is designed to accommodate other task-relevant factors through analogous supervision, but lip and identity are the only factors studied here.

However, this explicit supervision creates a computational obstacle: pretrained models for audio-visual synchronization and face recognition operate on pixels~\cite{syncsynd,deng2019arcface}, whereas the generator operates on video latents.
Consequently, evaluating a differentiable factor loss with these models would require decoding each predicted video through a heavyweight VAE and backpropagating through the decoder.
To remove this cost, we introduce \textbf{Latent Factor Proxies (LFPs)}, lightweight vision-transformer models trained to approximate the task-specific pixel-model representations directly from video latents.
Because the proxies remain frozen during generator optimization, gradients pass through their inputs to the generator without decoding the video in the factor-loss path, while separate proxies provide differentiable objectives for multiple factors.

Factor supervision must also be placed where it can address the corresponding optimization problem.
To determine this placement, we apply it in both ODE warmup and self-forcing DMD and compare the resulting stage ablations.
This comparison tests whether factor supervision should acquire or preserve task behavior at different stages.

We test whether these objectives improve the student on a source-video-disjoint CelebV-HQ benchmark of 300 clips.
We compare with the same-scale AvatarForcing baseline, the 14B teacher, and larger 14B avatar models to evaluate task fidelity, visual quality, and latency.
Additional ablations, proxy validation, efficiency measurements, long-horizon rollouts, and human preferences assess the mechanism and practicality of the approach.

Our contributions are fourfold:
\begin{itemize}
  \item We propose \methodname, which augments generative teacher matching with explicit target-factor supervision for streaming talking avatars, instantiated here with lip synchronization and identity preservation.
  \item We introduce Latent Factor Proxies that transfer task-specific pixel representations into latent-space supervision, eliminating video decoding from factor-loss computation during generator optimization.
  \item We study stage placement and show that the roles of factor supervision differ between ODE warmup and self-forcing DMD.
  \item Experiments show that Factor Forcing improves task fidelity over the same-scale AvatarForcing baseline and remains competitive with larger 14B avatar models at less than one-tenth of their per-frame inference latency.
\end{itemize}

\section{Related Work}
\label{sec:related}

\paragraph{Audio-driven avatars and lip synchronization.}
Recent audio-conditioned diffusion models generate expressive human videos from
speech and a reference image~\cite{tian2024emo,lin2025omnihuman1,gao2025wan}.
Wav2Lip and LatentSync instead emphasize speech--mouth alignment through
pretrained synchronization representations~\cite{Prajwal_2020,li2024latentsync}.
Our setting is distilled streaming avatar generation: speech drives a changing
articulation sequence, while the reference image supplies a persistent identity
target.

\paragraph{Streaming video distillation.}
Distribution Matching Distillation and DMD2 transfer a diffusion teacher into a
few-step generator~\cite{yin2024one,yin2024improved}.  Diffusion Forcing and
Self Forcing address sequence-level and autoregressive training issues
~\cite{chen2024diffusionforcing,huang2025selfforcing}, while AvatarForcing
combines ODE warmup with self-forced DMD for streaming avatars
~\cite{cui2026avatarforcing}.  We retain this two-stage foundation but add
explicit target-factor supervision to both stages, separating task fidelity
from teacher matching.

\paragraph{Task-aware distillation and latent supervision.}
Reward Forcing and Lip Forcing incorporate task signals into distribution
matching~\cite{lu2025reward,cho2026lipforcing}; Lip Forcing uses a forward-only
SyncNet reward to reweight DMD updates.  In contrast, Factor Forcing provides
separate differentiable objectives for multiple factors through latent proxies.
The proxies distill pixel-space SyncNet and ArcFace representations
~\cite{syncsynd,deng2019arcface} into predictors operating directly on video
latents.  They therefore complement, rather than replace, generative teacher
distillation and avoid repeatedly backpropagating through a heavy decoder.

\section{Methodology}
\label{sec:method}

\begin{figure*}[t]
  \centering
  \includegraphics[width=0.9\textwidth]{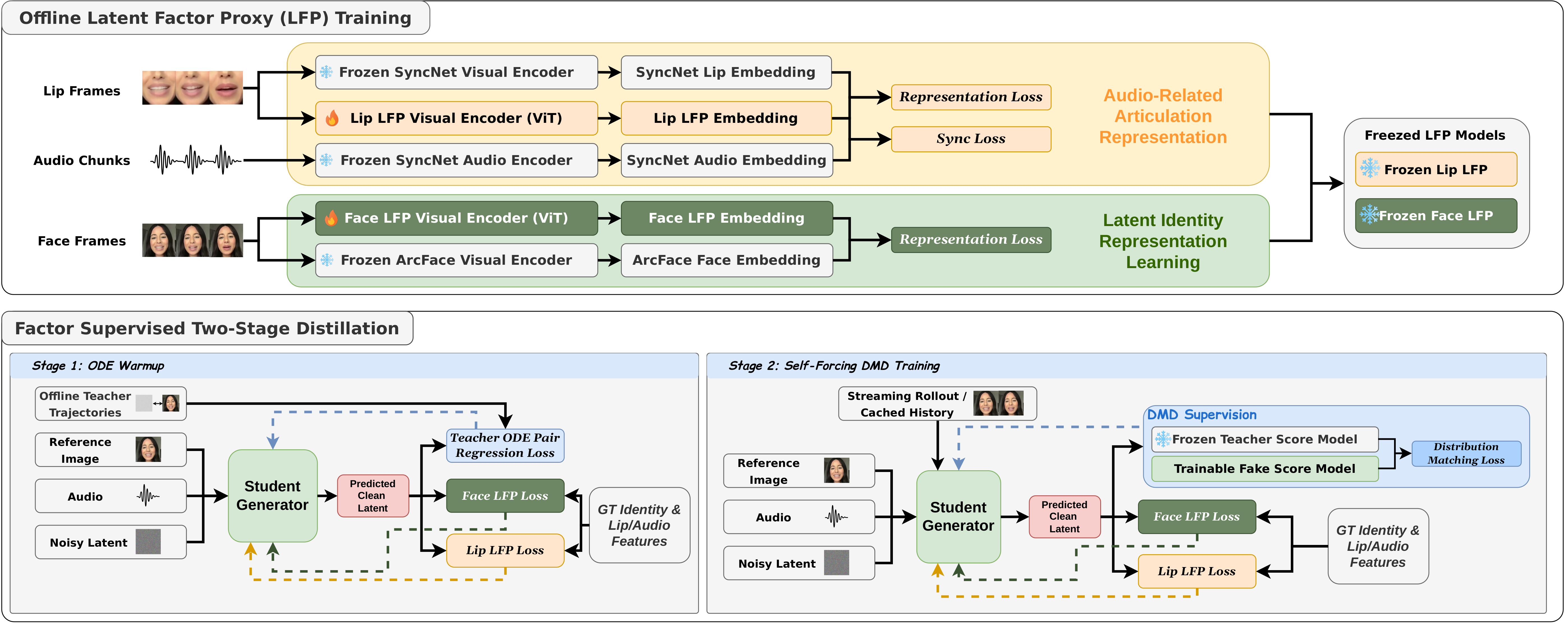}
  \caption{Overview of Factor Forcing. We train Lip and Identity Latent Factor
  Proxies offline by matching frozen pixel-space task models, then use the
  frozen proxies to provide differentiable factor supervision during ODE
  warmup and self-forcing DMD.}
  \label{fig:method}
\end{figure*}

Given a reference image $r$ and an audio stream $a$, \methodname{} trains a latent video generator to produce a streaming talking avatar.
Our approach combines generative teacher matching with task-specific factor objectives, implements these objectives through frozen latent proxies, and incorporates them into both ODE warmup and self-forcing distillation.
Figure~\ref{fig:method} summarizes proxy training and their use in both stages.

\subsection{Problem Formulation}
\label{sec:method:prelim}

Teacher matching provides generative supervision, but target-task requirements need explicit objectives.
Let $c=(r,a)$ denote the conditioning inputs, $G_\theta$ the student generator, and $\hat z_\theta$ its predicted clean video latents.
We use $\mathcal K$ to index target factors and $s\in\{W,D\}$ to index ODE warmup and self-forcing DMD.
The stage-dependent generator objective is
\begin{equation}
\label{eq:total}
\mathcal L^{(s)}
=\mathcal L_{\mathrm{distill}}^{(s)}
+\sum_{k\in\mathcal K}\lambda_k^{(s)}\mathcal L_k(\hat z_\theta,c).
\end{equation}
Here $\lambda_k^{(s)}\geq0$ controls the contribution of factor $k$ in stage $s$, including its omission when the weight is zero.
For DMD, the distillation term denotes the generator surrogate implementing the distribution-matching gradient.
The factorization is at the objective level: all terms update the same generator, so their effects can interact.

\subsection{Latent Factor Proxies}
\label{sec:method:proxy}

Direct use of a pixel-space task model $E_k$ would require evaluating $E_k(\mathcal D(\hat z_\theta))$ and differentiating through the video decoder $\mathcal D$.
We replace this path with a latent proxy $P_{\phi_k}$ trained on paired latent inputs $z$ and task representations $h_k=E_k(x)$:
\begin{equation}
\label{eq:proxy}
\phi_k^*=\argmin_{\phi_k}\,
\mathbb E_{(z,h_k)}\big[\ell_k^{\mathrm{proxy}}(P_{\phi_k}(z),h_k)\big].
\end{equation}
The proxy operates on task-specific latent crops; $\ell_k^{\mathrm{proxy}}$ denotes
the corresponding representation-fitting objective.  We train each proxy on
the generator's training distribution, making it a task-specific instrument,
not a general-purpose replacement for $E_k$.  Generalization to new identities
is provided by the learned generator, not claimed as a property of the frozen
proxy.  All GT targets are computed
from the original source pixels, while teacher and student targets, when used
for validation, are computed from their corresponding decoded videos.  Latent
inputs and targets must share the same temporal indexing; identical tensor
lengths alone do not ensure alignment.

During generator training, the proxy parameters remain fixed, but the factor losses differentiate through the proxy inputs.
Thus $\nabla_\theta\mathcal L_k$ passes through $P_{\phi_k^*}$ and $G_\theta$, not through $E_k$ or $\mathcal D$.
The proxies supply task gradients without decoding each training prediction and are unnecessary at inference.

\subsection{Time-Varying and Persistent Factors}
\label{sec:method:objective}

Lip synchronization follows a changing audio condition, whereas identity preservation maintains a condition specified once by the reference image.
We therefore use temporally aligned audio-visual supervision for lip motion and absolute plus trajectory supervision for identity.

\paragraph{Audio-driven lip supervision.}
Let $v_t=P_{\phi_{\mathrm{lip}}^*}(\hat z_\theta)_t$ be a predicted visual representation, $v_t^*$ its source-video target, and $u_t$ the corresponding frozen audio representation.
The index $t$ denotes a local synchronization window, not a single latent frame.
The Lip proxy predicts the visual representation from the latent crop; audio
enters only through the frozen SyncNet audio representation in the factor loss.
We combine representation fitting with audio-visual synchronization statistics:
\begin{equation}
\label{eq:sync}
\mathcal L_{\mathrm{lip}}
=\alpha_e\ell_{\mathrm{emb}}(v,v^*)
+\alpha_s\ell_{\mathrm{sync}}(v,v^*;u)
+\alpha_r\ell_{\mathrm{rank}}.
\end{equation}
The embedding term combines smooth-$L_1$, cosine, and norm matching.
The synchronization term matches confidence and minimum-distance statistics of audio-visual offset curves, comparing each visual window with temporally shifted audio windows.
An optional ranking term penalizes a predicted minimum distance worse than the cached teacher's by a margin; it is enabled only where a real teacher target is available.
These targets vary with speech rather than pulling every mouth configuration
toward a fixed representation.  For proxy fitting, we use the embedding
regression objective together with confidence, distance, and offset-ranking
losses from the frozen pixel-space SyncNet.  The final proxy also uses
reverse, freeze, and local-shuffle perturbations, a masked-latent auxiliary
objective, and a lightweight latent reconstruction term; the perturbation
terms are gradient-capped so that they cannot dominate representation
regression.  The same frozen proxy is then used in both warmup and DMD.

\paragraph{Persistent identity supervision.}
The reference specifies the person, but pose and expression change over time.
Let $q_t$ and $q_t^*$ be normalized predicted and source-video identity representations from the latent proxy and ArcFace, respectively~\cite{deng2019arcface}.
We use
\begin{equation}
\label{eq:id}
\mathcal L_{\mathrm{id}}
=\alpha_a\frac{1}{|\mathcal V|}\sum_{t\in\mathcal V}(1-q_t^\top q_t^*)
+\alpha_\tau\ell_{\mathrm{traj}}(q,q^*),
\end{equation}
where $\mathcal V$ contains valid identity positions.
The trajectory term matches full-dimensional displacements from early normalized mean embeddings and differences between successive valid representations, using smooth-$L_1$ penalties.
The predicted early anchor is detached when forming the displacement target.
This supervises identity throughout the sequence without requiring a constant facial representation under changing pose and articulation.
Although generation is conditioned on the reference image, frame-aligned source
labels are training-only targets for that same identity, not repeated reference
embeddings or additional inference inputs.

\paragraph{Proxy training instantiations.}
We use ViT-large proxies tailored to the two factor types.  The Lip proxy
consumes four-latent tight-lip crops and predicts SyncNet visual representations
and audio--visual statistics.  The Identity proxy consumes face-latent crops
and predicts a normalized residual ArcFace representation, trained with
identity-diversity and temporal-consistency terms.  Both proxies are selected
before generator training, frozen thereafter, and used only to backpropagate
factor gradients into the latent generator.  Detailed architectures, data
splits, augmentations, and loss weights are provided in the supplement.

\subsection{Factor-Supervised Two-Stage Distillation}
\label{sec:method:schedule}

Factor objectives must act on the predictions and conditioning histories encountered at each stage.
We preserve the base streaming generator and its ODE-to-DMD training structure~\cite{cui2026avatarforcing}, but include task-specific supervision in both optimization problems.
The learned proxies are shared across stages and remain frozen throughout generator training.

\paragraph{Shaping task behavior during ODE warmup.}
Warmup regresses teacher-generated trajectories to establish the student's mapping from noisy latents and conditioning to clean predictions.
Let $(z_\tau,z_0^T,c)$ denote a teacher trajectory sample at diffusion time $\tau$, its clean target, and its conditions.
With teacher-forced history $h^T$, the student predicts $\hat z^W=G_\theta(z_\tau,\tau,c;h^T)$.
Writing $\ell_{\mathrm{ODE}}$ for the base trajectory-regression loss, the warmup objective is
\begin{equation}
\label{eq:warmup}
\mathcal L_W=\mathbb E\left[
\ell_{\mathrm{ODE}}(\hat z^W,z_0^T)
+\lambda_{\mathrm{lip}}^W\mathcal L_{\mathrm{lip}}(\hat z^W,c)
+\lambda_{\mathrm{id}}^W\mathcal L_{\mathrm{id}}(\hat z^W,c)
\right].
\end{equation}
The teacher endpoint supplies the generative target, while the factor labels supply task supervision that need not reproduce the teacher's task scores.
Both gradients act on the same clean prediction, allowing the student to learn the teacher's generative mapping while adjusting speech-related motion and identity behavior.
Only student parameters selected by the base training configuration are updated; teacher targets, pixel-model labels, and proxy parameters remain fixed.

This changes the role of warmup in task-specific optimization without changing its underlying trajectory-regression formulation.
The additional objectives participate while the student learns its conditional mapping, instead of first committing to a teacher-only solution and introducing task constraints afterward.
For the audio-driven Lip factor, this stage provides the natural opportunity to acquire the temporal behavior before the train-to-test history shift; the relative benefit of this placement is tested by the stage ablation rather than assumed from the objective.

\paragraph{Maintaining task constraints under self-forcing.}
At deployment the generator conditions on its own outputs, not teacher-forced histories.
We therefore continue training with self-forced rollouts, denoted $\hat z^D=\mathcal R_\theta(\epsilon,c)$, where $\epsilon$ is the sampled noise and $\mathcal R_\theta$ follows the base streaming schedule.
Distribution matching uses the frozen generative teacher and a trainable fake-score model to obtain the generator update~\cite{yin2024one,yin2024improved}.
Denote that update direction by $g_{\mathrm{DMD}}$.
Our generator gradient is
\begin{equation}
\label{eq:dmdfactor}
\begin{split}
g_\theta^D={}&g_{\mathrm{DMD}}
+\lambda_{\mathrm{lip}}^D\nabla_\theta\mathcal L_{\mathrm{lip}}(\hat z^D,c)\\
&+\lambda_{\mathrm{id}}^D\nabla_\theta\mathcal L_{\mathrm{id}}(\hat z^D,c).
\end{split}
\end{equation}
The factor gradients act on generated latents encountered under the student's own history.
They supplement distribution matching as the model adapts to autoregressive conditioning, rather than assigning DMD only an appearance-polishing role.
The fake-score model retains its base training objective; the added factor losses update the generator, not the fake-score model or the proxies.

\paragraph{Full distribution matching across the denoising trajectory.}
We retain the full DMD gradient across denoising positions and spatial regions,
so factor supervision does not remove the generative signal for visual details
such as mouth boundaries, teeth, and surrounding texture.  We also retain the
base rollout's detached-history handling: the production rollout has five
four-frame blocks, but only the final four-frame prediction carries the active
graph.  Earlier blocks and cache updates are detached, so factor losses do not
backpropagate through the entire preceding history.

\paragraph{Stage-dependent factor placement.}
The weights $\lambda_k^W$ and $\lambda_k^D$ explicitly determine where each
factor acts.  Either objective may be enabled in warmup, DMD, or both, without
assuming a universal assignment of motion to warmup and identity to DMD.  Our
stage comparisons vary warmup and DMD-side supervision; they provide evidence
about stage-wise roles rather than a complete factorial identification.  In
particular, DMD-only versus both-stage supervision isolates the value of warmup
while keeping the subsequent DMD objective fixed.

\paragraph{Training and inference.}
We fit the proxies first, optimize the generator with Eq.~\ref{eq:warmup}, and
continue with Eq.~\ref{eq:dmdfactor}.  The proxies remain fixed and are not
evaluated at inference, where the student uses only the base reference/audio
conditioning and streaming denoising schedule.

\section{Experiments}
\label{sec:exp}

\subsection{Setup}
\label{sec:exp:setup}

\paragraph{Dataset.}
We evaluate on a source-video-disjoint, stratified set of 300 five-second clips
from CelebV-HQ~\cite{zhu2022celebv}, following AvatarForcing~\cite{cui2026avatarforcing}.
Each clip contains 80 source frames at 16\,fps and 16\,kHz audio.  The generator
and LFP manifests are source-video-disjoint; LFP fitting also uses GT-only
pairs, while teacher trajectories are required by warmup.  All GT task labels
are extracted from source pixels.  Generator training additionally draws
segments from original, AVSpeech, and Panda sources.  The Panda domain is the
single-speaker talking-video splits released with
TalkVerse~\cite{wang2025talkverse}, which standardizes, de-duplicates, and
audio--visually verifies clips curated from
Panda-70M~\cite{chen2024panda70m}; we use these TalkVerse-provided splits
directly rather than re-cutting Panda-70M ourselves.
For out-of-distribution long-horizon evaluation, we use HDTF videos that are
held out from both generator and LFP training.  Compared with the short clips
used for training and the main benchmark, HDTF provides substantially longer
continuous sequences from a different source distribution, allowing us to
evaluate whether self-forced generation remains stable beyond the training
clip duration; the sampling and rollout protocol are described in
Sec.~\ref{sec:exp:long}.

\paragraph{Metrics.}
We report SyncNet confidence (Sync-C, higher is better), audio-visual distance
(Sync-D, lower is better), and ArcFace cosine similarity (CSIM, higher is
better).  Identity drift is the last-ten-frame similarity minus the first-ten
frame similarity.  Visual quality uses pooled full-frame FID and FVD: we use
Inception-2015 pool3 features per frame and Kinetics-400 I3D features from
non-overlapping 16-frame windows, pooling features from all 300 clips before
each Fr\'echet distance.  Pooling is required rather than incidental, because a
Fr\'echet distance is a distribution-level estimator whose bias and variance
shrink only as the number of features grows; per-clip values over 80 frames are
too noisy to compare, so the reported number is a single point estimate over the
whole set and, unlike the per-clip metrics, cannot be given a paired test.
No face-cropped or facial-embedding Fr\'echet score is
reported as FID/FVD.  LPIPS is the mean full-frame perceptual distance to the
corresponding source frames, with lower values indicating closer appearance.

The primary evaluation remains Sync-C/Sync-D, CSIM, identity drift, FID/FVD, and
LPIPS; the two metrics below are \emph{auxiliary} diagnostics, not used for
ranking or model selection.  Because Sync-C/Sync-D and CSIM are computed with
the same SyncNet and ArcFace encoders that supervise the Lip and Identity
factors, a gain on those columns could reflect agreement with the evaluator
rather than a genuine improvement.  We therefore re-score the same videos with
two evaluators outside that supervision, so a task-fidelity claim that survives
a change of evaluator cannot be explained by shared supervision alone.
\emph{AdaFace-CSIM} repeats the reference-to-frame identity similarity using
AdaFace~\cite{kim2022adaface} in place of ArcFace, so the evaluator shares
neither its network nor its training set with the Identity LFP.
\emph{Mouth-Traj Corr} is the correlation between the generated and ground-truth
mouth-opening trajectories extracted by a landmark detector
(MediaPipe Face Landmarker~\cite{kartynnik2019facemesh}) rather than by a
learned audio-visual embedding.  Both follow the FID/FVD frame alignment and are
averaged over clips.

\paragraph{Comparison methods.}
We re-run the released AvatarForcing checkpoint on our fixed clips rather than
transcribing its reported numbers.  The teacher uses the same reference, audio,
decoder, and metric implementation.  Conventional baselines are included when
compatible public checkpoints can be evaluated under the same protocol; we do
not transfer numbers from another benchmark.

\paragraph{Experiment settings.}
Generated videos are decoded at $832\times480$ and contain 81 frames,
including the reference position.  Unless otherwise stated, training uses 500
warmup updates followed by 250 DMD generator updates.  \emph{Params} denotes
the loaded video DiT/UNet backbone, including adapted motion modules and
excluding text encoders, VAE, and audio encoders.  Latency is steady-state
wall-clock time per output frame on one A800~80\,GB using each method's official
inference setting; it includes VAE decoding and excludes model loading, metric
computation, data loading, disk I/O, and post-processing.  AvatarForcing and
Factor Forcing use cached conditioning.  LiveAvatar uses its released single-
GPU $704\times384$ LoRA-merged configuration, so its latency is not comparable
to published multi-GPU throughput figures.

\subsection{Overall Comparison}
\label{sec:exp:main}

\begin{table*}[t]
  \centering
  \caption{Overall comparison on CelebV-HQ. \textbf{Bold} and
  \underline{underline} mark the best and second-best values within each
  parameter group (13--14B/5B and 1.3B), respectively; GT and latency are not
  marked. The Ada-CSIM and Ada-Mouth-Traj Corr are the auxiliary independent-evaluator metrics
  of Sec.~\ref{sec:exp:setup}. GT Mouth-Traj Corr is 1 by
  construction and is omitted. The $p$ row reports paired $t$-tests of Ours
  against the strongest 1.3B SOTA baseline on identical clips; all
  differences favor Ours. FID and FVD are pooled Fr\'echet distances without a
  per-clip counterpart, so those cells are empty. Mouth-Traj Corr is tested on
  the clips where both models yield a valid trajectory.
  \textsuperscript{*}We will release the model and
  source code upon acceptance.}
  \label{tab:main}
  \scriptsize
    \setlength{\tabcolsep}{3.4pt}
  \begin{tabular}{@{}llcccccccccc@{}}
    \toprule
    Method & Params & Sync-C $\uparrow$ & Sync-D $\downarrow$ & CSIM $\uparrow$ & Ada-CSIM $\uparrow$ & ID drift & LPIPS $\downarrow$ & FID $\downarrow$ & FVD $\downarrow$ & MT-Corr $\uparrow$ & Lat.\ (s/fr.) $\downarrow$ \\
    \midrule
    FantasyTalking~\cite{wang2025fantasytalking} & 14B & 2.503 & 10.744 & 0.785 & 0.818 & \textbf{0.004} & \textbf{0.071} & 42.41 & 91.09 & 0.280 & 19.85 \\
    OmniAvatar~\cite{gan2025omniavatar} & 14B & \underline{5.397} & \underline{7.924} & \underline{0.842} & \textbf{0.883} & -0.101 & 0.079 & \underline{14.91} & 81.93 & 0.325 & 22.22 \\
    MultiTalk~\cite{kong2025multitalk} & 14B & \textbf{5.547} & \textbf{7.768} & 0.753 & 0.781 & -0.133 & 0.112 & 41.56 & 110.62 & \textbf{0.458} & 15.11 \\
    LiveAvatar~\cite{huang2025liveavatar} & 14B & 4.330 & 9.082 & 0.760 & 0.776 & -0.104 & 0.120 & 37.80 & 130.71 & 0.255 & 1.82 \\
    HunyuanVideo-Avatar~\cite{chen2025hunyuanvideoavatar} & 13B & 4.752 & 8.648 & 0.729 & 0.747 & \underline{-0.039} & 0.128 & 36.07 & 83.72 & \underline{0.393} & 10.41 \\
    Wan-S2V-14B (Teacher)~\cite{gao2025wan} & 14B & 2.731 & 10.50 & \textbf{0.862} & \underline{0.864} & -0.097 & \underline{0.078} & \textbf{14.10} & \textbf{60.08} & 0.355 & 7.41 \\
    \midrule
    Hallo3~\cite{cui2025hallo3} & 5B & 3.908 & 9.525 & 0.742 & 0.763 & -0.131 & 0.111 & 20.24 & \underline{80.63} & 0.401 & 17.81 \\
    \midrule
    EchoMimicV2~\cite{chen2025echomimicv2} & 1.3B & 1.764 & \underline{11.227} & 0.530 & 0.611 & \textbf{-0.034} & 0.150 & 30.43 & 158.19 & 0.252 & 0.49 \\
    StableAvatar~\cite{tu2025stableavatar} & 1.3B & 1.782 & 12.00 & \underline{0.742} & \underline{0.768} & -0.189 & 0.115 & \textbf{14.82} & \textbf{50.88} & 0.156 & 7.56 \\
    AvatarForcing~\cite{cui2026avatarforcing} & 1.3B & \underline{2.491} & 11.36 & 0.620 & 0.605 & -0.128 & \underline{0.091} & 18.943 & \underline{83.03} & \underline{0.340} & 0.14 \\
    \methodname{} (Ours)$^{\ast}$ & 1.3B & \textbf{4.127} & \textbf{9.077} & \textbf{0.870} & \textbf{0.870} & \underline{-0.105} & \textbf{0.063} & \underline{17.02} & 89.99 & \textbf{0.402} & 0.14 \\
    \midrule
    \multicolumn{2}{@{}l}{$p$ vs.\ strongest 1.3B SOTA} & $p<0.0001$ & $p<0.0001$ & $p<0.0001$ & $p<0.0001$ & -- & $p<0.0001$ & -- & -- & $p<0.0001$ & -- \\
    \midrule
    GT reference & -- & 5.134 & 8.267 & 0.835 & 0.848 & -0.102 & 0.098 & -- & -- & -- & -- \\
    \bottomrule
  \end{tabular}
\end{table*}

\paragraph{Task fidelity and visual quality.}
Factor Forcing improves the primary task-fidelity objectives over the same-scale
streaming baseline: it achieves stronger synchronization and reference-image
similarity, together with better frame-level perceptual quality.  Because this
comparison uses the same model scale and inference setting, the consistent
task-fidelity gains support the usefulness of LFP supervision.  Compared with the
larger 14B SOTA avatar models, Factor Forcing remains competitive in task fidelity
and frame-level perceptual quality despite its smaller student backbone.  Its FVD
remains weaker than the teacher, since the proposed factors directly supervise
task representations rather than the full temporal feature distribution.  Compared
with the generative teacher, it achieves stronger lip synchronization and better
frame-level perceptual quality at approximately $53\times$ lower per-frame
latency.  This result supports that LFP supervision helps the
distilled student improve task fidelity beyond the behavior obtained through
teacher matching alone, specifically on the temporal objective rather than on
identity preservation, which the teacher already provides.

\subsection{Ablations}
\label{sec:exp:ablation}

\paragraph{Warmup factor ablation.}
We first enable neither factor, Lip only, Identity only, or both during warmup.
This examines the factor-specific supervision before self-forced distribution
matching and uses independently evaluated pixels rather than proxy scores.
All rows use 500 warmup updates and the same 300-clip official Wan VAE
evaluation. FID/FVD are pooled over all 300 clips.

\begin{table}[!t]
  \centering
  \caption{Warmup factor ablation. Lip supervision primarily changes
  synchronization, while Identity supervision primarily changes reference
  similarity; the joint objective exposes their interaction. ID drift is the
  last-ten-frame identity similarity minus the first-ten-frame similarity, so a
  value closer to zero is better.}
  \label{tab:ablation}
  \scriptsize
  \setlength{\tabcolsep}{1.75pt}
  \begin{tabular}{@{}lrrrrrrr@{}}
    \toprule
    Variant & Sync-C $\uparrow$ & Sync-D $\downarrow$ & CSIM $\uparrow$ & ID drift & LPIPS $\downarrow$ & FID $\downarrow$ & FVD $\downarrow$ \\
    \midrule
    Warmup w/o both & 1.629 & 11.329 & 0.722 & -0.207 & 0.100 & 17.565 & 70.845 \\
    Warmup w/o id & 4.067 & 9.240 & 0.708 & -0.230 & 0.099 & 18.090 & 82.087 \\
    Warmup w/o lip & 1.659 & 11.279 & \textbf{0.797} & \textbf{-0.182} & 0.090 & \textbf{17.311} & \textbf{67.895} \\
    Warmup with lfp & \textbf{4.154} & \textbf{9.204} & 0.750 & -0.209 & \textbf{0.086} & 18.550 & 81.901 \\
    \bottomrule
  \end{tabular}
\end{table}

Relative to factor-free warmup, adding Lip supervision substantially improves
the synchronization measures, while the Lip-only variant also improves
frame-level perceptual quality.  Adding Identity supervision instead gives the
strongest reference similarity and temporal identity stability, together with
improved perceptual and full-frame distribution quality.  Enabling both factors
retains the synchronization gain and achieves the best LPIPS, indicating that
the two objectives provide distinct and complementary gradients.  Since all
variants use the same warmup budget, data, and evaluation protocol, these
controlled changes support that LFP supervision steers warmup toward the
corresponding task factors rather than merely changing the amount of training.

\paragraph{DMD factor and stage placement ablation.}
To examine the role of factor supervision during DMD, the upper block starts
from the same \emph{Warmup + Both} checkpoint and changes only the DMD-side
factor terms.  The final DMD + Both configuration uses base DMD weight $1$,
Lip LFP weight $2$, Identity weight $0.1$, lip-region DMD weight $10$, and zero
Identity weight inside the lip region.

The lower block examines whether DMD can establish the factors when warmup does
not contain factor supervision.  All rows use 250 DMD updates, the same 300
clips, official Wan VAE decoding, and pooled visual metrics; no
development-subset results are substituted.

\begin{table}[t]
  \centering
  \caption{DMD factor and stage placement ablation. The upper block changes
  only DMD-side factor supervision from the same factor-supervised warmup
  checkpoint. The lower block starts DMD from factor-free warmup. \textbf{Bold}
  marks the best value per column within each block; ID drift is marked by the
  value closest to zero.}
  \label{tab:dmd-factor-ablation}
  \scriptsize
  \setlength{\tabcolsep}{0.8pt}
  \begin{tabular}{@{}lrrrrrrr@{}}
    \toprule
    Variant & Sync-C $\uparrow$ & Sync-D $\downarrow$ & CSIM $\uparrow$ & ID drift & LPIPS $\downarrow$ & FID $\downarrow$ & FVD $\downarrow$ \\
    \midrule
    DMD w/o both & 3.835 & 9.464 & 0.893 & -0.089 & 0.070 & 18.257 & \textbf{86.522} \\
    DMD w/o id & 4.116 & 9.108 & 0.873 & -0.105 & 0.064 & 17.689 & 91.987 \\
    DMD w/o Lip & 3.777 & 9.507 & \textbf{0.898} & \textbf{-0.086} & 0.070 & 17.775 & 87.224 \\
    Factor Forcing & \textbf{4.127} & \textbf{9.077} & 0.870 & -0.105 & \textbf{0.063} & \textbf{17.024} & 89.988 \\
    \midrule
    Warmup + DMD only & 1.694 & 11.257 & \textbf{0.870} & \textbf{-0.115} & 0.066 & \textbf{15.892} & 78.179 \\
    Warmup + DMD both & \textbf{2.092} & \textbf{10.854} & 0.845 & -0.137 & \textbf{0.064} & 16.303 & \textbf{69.228} \\
    \bottomrule
  \end{tabular}
\end{table}

With factor-aware warmup fixed, removing Lip supervision lowers synchronization,
whereas Lip-only DMD retains the joint configuration's synchronization,
showing that Lip LFP preserves the dynamics acquired during warmup.  Adding
Identity supervision on top of Lip supervision improves FID, FVD, and LPIPS
while preserving the synchronization benefit.  This indicates that Identity
acts as an auxiliary appearance regularizer during DMD, balancing the
task-oriented Lip objective against full-frame visual quality.  The joint
configuration therefore combines warmup-acquired task behavior with a more
favorable quality--fidelity trade-off than Lip-only DMD.

The lower block provides supporting evidence that the two factors can play
different roles across stages.  For Lip, introducing factor supervision only
after factor-free warmup produces a limited synchronization improvement, much
smaller than the gain from adding Lip supervision during warmup.  This pattern
suggests that Lip behavior is primarily acquired during warmup, while DMD-side
Lip supervision mainly preserves it during self-forced adaptation.  Identity
shows a complementary pattern: after the subsequent DMD stage, CSIM is higher
than at the factor-free warmup checkpoint, while the matched comparison with
factor-aware warmup retains an additional identity-similarity advantage after
the same DMD optimization.  Thus, identity behavior learned during warmup is
carried into DMD and contributes to the final identity fidelity.  Together,
these observations motivate stage-aware factor allocation, but do not by
themselves establish a universal stage preference for every factor.

\subsection{LFP Validation and Practicality}
\label{sec:exp:lfp}

We first validate the proxies independently of the generator on training-
included diagnostics from their fitting data.  The Lip proxy uses the
corrected 74,987-example pool spanning Original, AVSpeech, and TalkVerse Panda
domains; the Identity proxy uses 100 segments (2,000 valid latent rows) from
its 40,506-segment split.  Pixel targets come from the original source frames.
Table~\ref{tab:lfp} reports representation cosine similarity and ordering
correlation.  For Lip, the latter is Pearson $r$ between 31-point SyncNet
audio--visual offset curves over $\delta\in[-15,15]$ frames; for Identity, it
is Spearman $\rho$ between proxy and ArcFace pairwise similarities over valid
frame pairs.  We report training-included fit because the frozen proxies
supervise the same training distributions, not held-out generalization;
architectures, data construction, optimization, and efficiency scope are in
the supplement.

\begin{table}[t]
  \centering
  \caption{Latent Factor Proxy fit diagnostic. We report cosine similarity
  with the corresponding pixel-space representation and ordering correlation
  (Pearson $r$ for the Lip offset curve; Spearman $\rho$ for Identity frame
  pairs) on the stated training-included probe.}
  \label{tab:lfp}
  \footnotesize
  \setlength{\tabcolsep}{0pt}
  \begin{tabular*}{\columnwidth}{@{\extracolsep{\fill}}lcc@{}}
    \toprule
    Proxy & Cosine similarity & Ordering corr. \\
    \midrule
    Lip LFP vs. SyncNet & 0.811 & $r=0.981$ (offset) \\
    Identity LFP vs. ArcFace & 0.890 & $\rho=0.813$ (all pairs) \\
    \bottomrule
  \end{tabular*}
\end{table}

Both proxies are frozen during generator training and used only as
differentiable latent objectives. On the training-included fitting diagnostics, the Lip proxy agrees with
SyncNet representations and offset ordering, while the Identity proxy
preserves pairwise ArcFace ordering despite the more difficult residual
representation target.  These diagnostics support using the proxies as
training-time surrogate objectives on the fitting distribution, not as
replacement evaluation metrics or evidence of gradient equivalence to the
pixel-space evaluators or broad unseen-identity generalization.

\subsection{Training Efficiency}
\label{sec:exp:efficiency}

We compare the latent-proxy path with an in-loop pixel path that decodes
through the official Wan VAE and backpropagates through SyncNet and ArcFace.
Measurements use one A800 80GB GPU under the same sequence length and
resolution; the LFP path performs no decoder call in its factor-loss loop.

\begin{table}[t]
  \centering
  \caption{Training cost on one A800 80GB GPU. Time is seconds per update;
  memory is peak allocated GiB. Pixel runs OOM during VAE decoding, so their
  memory entries are failure peaks rather than complete-update requirements.}
  \label{tab:training-efficiency}
  \footnotesize
  \setlength{\tabcolsep}{0pt}
  \begin{tabular*}{\columnwidth}{@{\extracolsep{\fill}}lrr@{\hspace{6pt}}lrr@{}}
    \toprule
    \multicolumn{3}{c}{Warmup} & \multicolumn{3}{c}{DMD} \\
    Supervision & Time (s) & Peak (GiB) & Supervision & Time (s) & Peak (GiB) \\
    \midrule
    ODE only & 8.993 & 17.605 & DMD only & 49.809 & 66.678 \\
    LFP      & 9.131 & 18.776 & LFP      & 49.697 & 67.946 \\
    Pixel    & OOM   & 69.288 & Pixel    & OOM   & 77.935 \\
    \bottomrule
  \end{tabular*}
\end{table}

Table~\ref{tab:training-efficiency} shows that LFP introduces only a small
training overhead, while the DMD cost remains within run-to-run variation.
The pixel paths fail during VAE decoding before a complete update, supporting
the practicality of latent proxies for adding task supervision to training.

\subsection{Long-Horizon Evaluation}
\label{sec:exp:long}

We randomly sample ten source-disjoint HDTF videos held out from training,
each approximately 200--300 seconds long.  We use one reference and continuous
audio rather than concatenated short clips; metrics are measured over aligned
windows from the observed rollouts.

\begin{table}[t]
  \centering
  \caption{Long-horizon evaluation over continuous HDTF rollouts. ``$\Delta$''
  is the final-minus-initial window average; smaller $|\Delta|$ indicates
  better temporal stability. Global ID drift is the last-ten-frame minus
  first-ten-frame CSIM. \textbf{Bold} marks the best value among the generated
  models; GT is separated by a rule and does not enter the ranking, serving only
  as a reference. Teacher coverage is incomplete under the full-length
  protocol, with no partial substitute inserted.}
  \label{tab:long-horizon}
  \footnotesize
  \setlength{\tabcolsep}{0pt}
  \begin{tabular*}{\columnwidth}{@{\extracolsep{\fill}}lccccccc@{}}
    \toprule
    Method & CSIM & Sync-C & $\Delta$Sync-C & Sync-D & $\Delta$Sync-D & ID drift & DeltaE \\
    \midrule
    AvatarForcing & 0.637 & 3.889 & \textbf{-0.214} & 10.917 & -0.168 & -0.180 & 1.583 \\
    Teacher & 0.819 & 3.585 & -0.630 & 10.399 & $+$0.035 & -0.159 & 1.061 \\
    Factor Forcing & \textbf{0.852} & \textbf{5.851} & -0.273 & \textbf{8.621} & \textbf{-0.221} & \textbf{-0.099} & \textbf{0.911} \\
    \midrule
    GT & 0.888 & 7.713 & -0.262 & 7.099 & -0.106 & -0.060 & 0.930 \\
    \bottomrule
  \end{tabular*}
\end{table}

Across the observed rollouts, Factor Forcing retains higher identity similarity
and synchronization than AvatarForcing with less drift and lower DeltaE.
Because both students use the same audio, reference, rollout protocol, and
windows, this controlled comparison supports improved long-horizon task
fidelity and stability; GT and the incompletely covered Teacher serve as
reference points rather than direct rankings.

\subsection{Subjective Evaluation}
\label{sec:exp:subjective}

We conduct a blinded pairwise study comparing Factor Forcing with AvatarForcing,
the teacher, StableAvatar, MultiTalk, and GT using matched references and videos.
Fifteen participants (7 male, 8 female) each evaluate five clips sampled without
replacement from the 300-clip set.  For each clip, they comparing Factor Forcing with the five comparison methods,
yielding 25 A/B comparisons per participant.  They rate
lip alignment, identity, motion naturalness, visual quality, and overall
preference; ties count half, unsure responses are excluded, and participant-level
 means with bootstrap 95\% intervals are reported.  The study was approved by
 an institutional review board; its details are withheld for
 double-blind review and will be provided after review.  Informed
 consent was obtained through the study website, and no participant identifiers
 were recorded.

\begin{table}[!t]
  \centering
  \caption{Human pairwise preference rate for Factor Forcing over each
  comparator.  Each cell reports the participant-level mean preference rate;
  the smaller parenthesized line gives the 95\% participant-bootstrap confidence
  interval.  Ties count as half a preference and unsure responses are excluded.}
  \label{tab:subjective}
  \small
  \renewcommand{\arraystretch}{1.05}
  \setlength{\tabcolsep}{0pt}
  \begin{tabular*}{\columnwidth}{@{\extracolsep{\fill}}lccccc@{}}
    \toprule
    Comparator & Sync. & Identity & Motion & Visual & Overall \\
    \midrule
    AvatarForcing & \shortstack{0.91\\[-2pt]{\fontsize{4pt}{4.5pt}\selectfont\textsf{(0.82--0.97)}}} & \shortstack{0.79\\[-2pt]{\fontsize{4pt}{4.5pt}\selectfont\textsf{(0.69--0.89)}}} & \shortstack{0.76\\[-2pt]{\fontsize{4pt}{4.5pt}\selectfont\textsf{(0.61--0.88)}}} & \shortstack{0.83\\[-2pt]{\fontsize{4pt}{4.5pt}\selectfont\textsf{(0.73--0.92)}}} & \shortstack{0.88\\[-2pt]{\fontsize{4pt}{4.5pt}\selectfont\textsf{(0.79--0.95)}}} \\
    Teacher       & \shortstack{0.83\\[-2pt]{\fontsize{4pt}{4.5pt}\selectfont\textsf{(0.74--0.92)}}} & \shortstack{0.77\\[-2pt]{\fontsize{4pt}{4.5pt}\selectfont\textsf{(0.64--0.89)}}} & \shortstack{0.62\\[-2pt]{\fontsize{4pt}{4.5pt}\selectfont\textsf{(0.43--0.79)}}} & \shortstack{0.73\\[-2pt]{\fontsize{4pt}{4.5pt}\selectfont\textsf{(0.62--0.84)}}} & \shortstack{0.84\\[-2pt]{\fontsize{4pt}{4.5pt}\selectfont\textsf{(0.73--0.94)}}} \\
    StableAvatar  & \shortstack{0.88\\[-2pt]{\fontsize{4pt}{4.5pt}\selectfont\textsf{(0.76--0.98)}}} & \shortstack{0.86\\[-2pt]{\fontsize{4pt}{4.5pt}\selectfont\textsf{(0.72--0.97)}}} & \shortstack{0.77\\[-2pt]{\fontsize{4pt}{4.5pt}\selectfont\textsf{(0.64--0.89)}}} & \shortstack{0.76\\[-2pt]{\fontsize{4pt}{4.5pt}\selectfont\textsf{(0.62--0.88)}}} & \shortstack{0.88\\[-2pt]{\fontsize{4pt}{4.5pt}\selectfont\textsf{(0.76--0.97)}}} \\
    MultiTalk     & \shortstack{0.47\\[-2pt]{\fontsize{4pt}{4.5pt}\selectfont\textsf{(0.27--0.68)}}} & \shortstack{0.64\\[-2pt]{\fontsize{4pt}{4.5pt}\selectfont\textsf{(0.49--0.79)}}} & \shortstack{0.44\\[-2pt]{\fontsize{4pt}{4.5pt}\selectfont\textsf{(0.27--0.63)}}} & \shortstack{0.49\\[-2pt]{\fontsize{4pt}{4.5pt}\selectfont\textsf{(0.29--0.68)}}} & \shortstack{0.42\\[-2pt]{\fontsize{4pt}{4.5pt}\selectfont\textsf{(0.22--0.62)}}} \\
    GT            & \shortstack{0.42\\[-2pt]{\fontsize{4pt}{4.5pt}\selectfont\textsf{(0.27--0.59)}}} & \shortstack{0.47\\[-2pt]{\fontsize{4pt}{4.5pt}\selectfont\textsf{(0.31--0.61)}}} & \shortstack{0.23\\[-2pt]{\fontsize{4pt}{4.5pt}\selectfont\textsf{(0.08--0.41)}}} & \shortstack{0.31\\[-2pt]{\fontsize{4pt}{4.5pt}\selectfont\textsf{(0.18--0.48)}}} & \shortstack{0.33\\[-2pt]{\fontsize{4pt}{4.5pt}\selectfont\textsf{(0.19--0.49)}}} \\
    \bottomrule
  \end{tabular*}
\end{table}

The observed preference rates favor Factor Forcing over both 1.3B baselines in
all five dimensions, especially synchronization and overall quality, and favor it
over the 14B teacher in overall preference and facial-motion naturalness.

\begin{figure}[t]
  \centering
  \includegraphics[width=0.9\columnwidth]{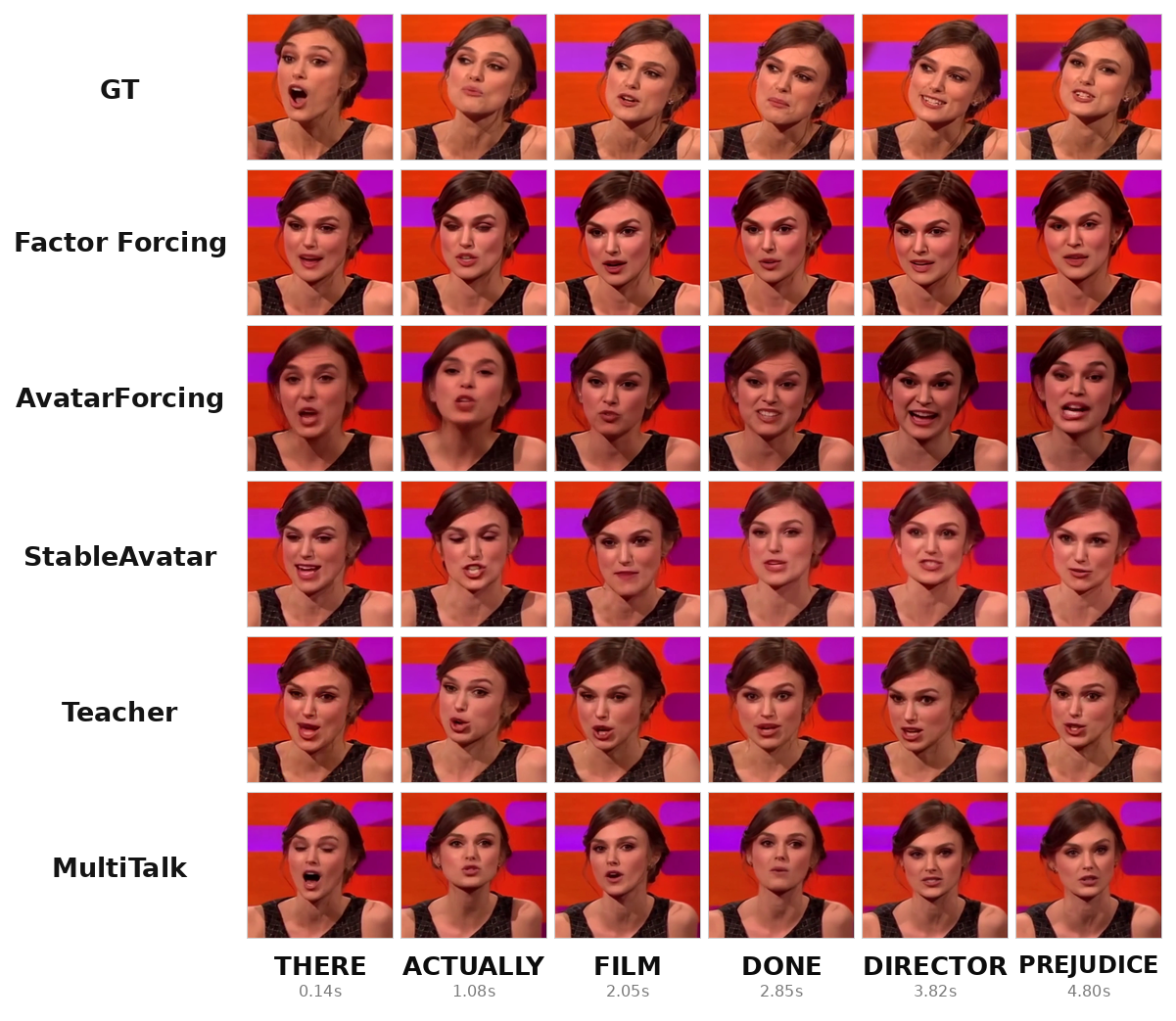}
  \caption{Qualitative visualization from one of the clips used in the user
  study.  Each row shows the same six instants for the same reference
  identity and audio sequence.}
  \label{fig:user-study-sequence}
\end{figure}

\section{Conclusion}
\label{sec:conclusion}

We presented Factor Forcing, a two-stage distillation framework for streaming
talking avatars.  Latent Factor Proxies transfer lip-synchronization and
identity supervision from pixel-space evaluators to the latent training loop,
enabling factor-aware warmup and self-forced DMD.  On CelebV-HQ, our 1.3B
student improves task fidelity and frame-level perceptual quality over the
strongest same-scale baseline, while retaining competitive task fidelity with
larger 14B avatar models at less than one-tenth of their per-frame latency.
Long-horizon rollouts and human preferences support its streaming value.
Our ablations show that placement matters: warmup acquires audio-conditioned
lip dynamics, while DMD-side Lip supervision preserves them during self-forcing;
Identity supervision regularizes appearance.  We study these two factors;
broader factor coverage and longer-horizon conditions remain future work.

%
%
%
\section*{LLM Usage Statement}
\label{sec:llm}

\newif\ifllmused
\llmusedtrue

\ifllmused
We used large language model (LLM) assistants in the parts of this work listed
below. The authors designed the method, decided every experiment, verified all
code and results, and take full responsibility for all content and claims.

\begin{itemize}
  \item \textbf{Code.} We used GPT-6 Astra, an agentic coding assistant, to
        help write and refactor training and evaluation scripts and to implement
        parts of the pipeline. All generated code was reviewed, run, and
        validated by the authors.
  \item \textbf{Writing and editing.} We used GPT-6 Astra for language
        editing of the abstract, introduction, related work, and experiments,
        including grammar correction, rephrasing, and shortening. The
        technical content and all claims are the authors' own.
  \item \textbf{Literature search.} The literature was searched, selected,
        and verified by the authors. LLMs like GPT-6 Astra was not used for literature
        retrieval or citation selection.
  \item \textbf{Figures and tables.} We used GPT-6 Astra for layout
        suggestions and presentation edits. The final figures, tables, numbers,
        and captions were prepared and verified by the authors.
  \item \textbf{Data and experiments.} GPT-6 Astra was not used to collect,
        label, or annotate training or evaluation data, design experiments, or
        alter any reported result. The authors made all experimental decisions, collect public datasets,
        run the experiments, and verified the reported results.
\end{itemize}
\else
No LLMs or generative AI tools were used in this work.
\fi

{
    \small
    \bibliographystyle{ieeenat_fullname}
    \bibliography{main}
}


\end{document}